\pdfoutput=1
\documentclass{article}

\usepackage{arxiv}

\usepackage[utf8]{inputenc}
\usepackage[T1]{fontenc}
\usepackage{hyperref}
\usepackage{url}
\usepackage{booktabs}
\usepackage{amsfonts}
\usepackage{microtype}
\usepackage{graphicx}
\usepackage{natbib}
\usepackage{doi}

\usepackage{amsmath}
\usepackage{amssymb}
\usepackage{mathtools}
\usepackage{amsthm}
\usepackage[capitalize,noabbrev]{cleveref}
\usepackage{xspace}
\usepackage{placeins}

\theoremstyle{plain}
\newtheorem{proposition}{Proposition}

\newcommand{\method}{CausalFlow\xspace}
\newcommand{\dE}{$\Delta E_{00}$\xspace}

\title{Blocking Background Drift at Its Source:\texorpdfstring{\\}{ }Decoupling Drift from the Edit in Multi-Turn Flow Editing}

\author{
	Haoyu Tang \\
	School of Computer Science and Technology \\
	Tongji University, Shanghai, China \\
	\texttt{2454307@tongji.edu.cn} \\
	\And
	Mingyu Gao \\
	School of Aeronautics and Astronautics \\
	Shanghai Jiao Tong University, Shanghai, China \\
	\texttt{060716-051120@sjtu.edu.cn} \\
	\AND
	Xueyuan Zhu \\
	School of Computer Science and Information Engineering \\
	Hefei University of Technology, Hefei, China \\
	\texttt{2024212346@mail.hfut.edu.cn} \\
	\And
	\href{https://orcid.org/0000-0002-1312-0146}{\includegraphics[scale=0.06]{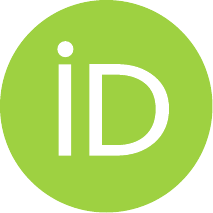}\hspace{1mm}Yang Liu}\thanks{Corresponding author.} \\
	College of Electronic and Information Engineering \\
	Tongji University, Shanghai, China \\
	\texttt{yangliu25@tongji.edu.cn} \\
}

\renewcommand{\shorttitle}{Blocking Background Drift at Its Source in Multi-Turn Flow Editing}

\hypersetup{
	pdftitle={Blocking Background Drift at Its Source: Decoupling Drift from the Edit in Multi-Turn Flow Editing},
	pdfsubject={cs.CV},
	pdfauthor={Haoyu Tang, Mingyu Gao, Xueyuan Zhu, Yang Liu},
	pdfkeywords={image editing, flow matching, diffusion transformer, VAE, multi-turn editing},
}

\begin{document}
\maketitle

\begin{abstract}
When instruction-based edits are chained on one photograph, the background drifts in regions that no instruction mentions, accumulating over turns. Prior analysis regards the drift of the diffusion transformer (DiT) as inseparable from the edit, and remedies pull part of the image back to an earlier state, treating legitimate changes and errors alike in that part and leaving the drift in the rest. We find that this drift can be decoupled from the edit within a single denoising step, where the background velocity of a reference-conditioned editor splits into the model's habit, instruction leakage through text attention, and the edit itself arriving through image attention. Based on this, we propose \method, a training-free method that removes the habit and the leakage without locking the background, and resolves the GroupNorm coupling that spreads a local edit across the background in the variational autoencoder (VAE). Experiments on three-turn sessions and ten-turn chains show that \method drifts significantly less than every non-locking baseline. It also comes close to a locked editor equipped with the same VAE components, with no significant difference in instruction following, and transfers to a second editor.
\end{abstract}


\section{Introduction}
\label{sec:intro}

\begin{figure}[!htb]
\centering
\includegraphics[width=0.62\textwidth]{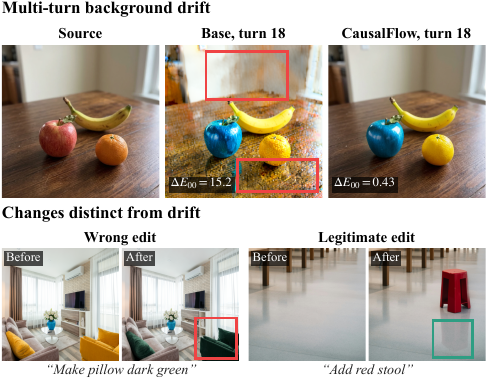}
\caption{Top: source and turn-18 outputs after alternating recolorings of the two fruits, with far-background CIEDE2000 color difference \dE \citep{sharma2005ciede2000}. Bottom: one edit each of the base editor and \method. Red boxes mark unintended changes, the teal box a reflection.}
\label{fig:teaser}
\end{figure}

Instruction-based image editing has moved quickly from research to practice. Early diffusion editors re-noised an image or steered its attention maps \citep{meng2022sdedit,hertz2023p2p}; editors trained on pairs of instructions and images then let a user simply write the change \citep{brooks2023instructpix2pix,zhang2023magicbrush,sheynin2024emuedit}; and current editors built on diffusion transformers read the instruction and the image through joint attention and carry out object-level edits reliably \citep{bfl2026klein,wu2025omnigen2}. With a single edit no longer the bottleneck, use has shifted to sequences: a user rarely states every wish at once, but changes one thing, looks, and asks for the next, so the same photograph passes through the editor again and again \citep{zhou2025multiturn,chen2026edival}. Each pass also changes a little of what nobody asked for, and over repeated turns the untouched wall and tabletop in \cref{fig:teaser} degrade visibly although no instruction mentioned them.

\begin{figure}[!htb]
\centering
\includegraphics[width=\textwidth]{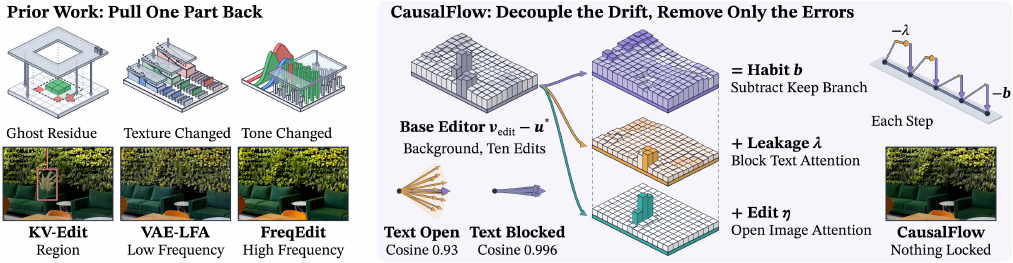}
\caption{Left: what prior methods pull back to an earlier state, drawn schematically above real turn-9 outputs on Long-15 chain 3. Right: the measured deviation of the edit velocity from the ideal velocity on the same turn, split into habit, text leakage, and edit as defined in \cref{sec:method}; the arrow fans show measured background drift directions over its ten edits.}
\label{fig:paradigm}
\end{figure}

This drift is neither an instruction-following failure nor a legitimate edit (\cref{fig:teaser}). The editor changes the right object and still alters the rest of the image. Not every change outside the object is an error, however. A newly added object casts a shadow, and a removed object takes its reflection with it. We call such changes edits. An error is a change that no instruction asked for and that the edit does not physically imply, such as a color cast that spreads from a recolored object over a wall. The goal of this paper is to remove the errors at their source and leave the edit to the editor.

Previous work has not separated this drift from the edit. VAE-LFA \citep{wang2026vaelfa} finds that the diffusion transformer (DiT) drifts even when asked to keep the image, regards this drift as coupled with the edit through the latent state, and accordingly eases its low-frequency part by aligning each edited latent to a running average of earlier rounds. It treats the autoencoder as stable noise removed by skipping its round trips. Other remedies pull a spatial region \citep{zhu2025kvedit} or the high-frequency band \citep{liao2026freqedit} back to the source. Pulling a part back is a form of locking (\cref{fig:paradigm}): it treats errors and edits alike in that part, and it cannot reach the drift in the parts it leaves open.

We find that the drift of the DiT can be decoupled from the edit within one denoising step. A reference-conditioned DiT reads the instruction, the noisy target, and the reference latent through joint attention. Across turns, errors of the DiT enter the next state and become entangled with later edits; at a single state, the background velocity has three parts. A \emph{habit} of the model moves the background even under the keep instruction and depends on the state rather than on the instruction; the instruction \emph{leaks} through the text channels of attention into non-target tokens, directly and through the reference tokens; and the edit itself arrives through image attention. Under an edit, the background deviates from the ideal velocity in nearly the same way as under the keep instruction. The two deviations differ by about a quarter of the habit, and by only about a tenth once the instruction is blocked from non-target tokens, less than paraphrasing the keep prompt changes the habit (\cref{fig:bias}). The remaining background deviation is therefore the habit.

Once decoupled, the two errors of the DiT can be removed without closing the path through which the edit arrives. \method routes only the text channels of attention, so that non-target tokens read the keep prompt, and subtracts the habit measured by a keep branch at the same state; image self-attention stays open, so every token still attends to the whole image.

\begin{figure}[!htb]
\centering
\includegraphics[width=0.78\textwidth]{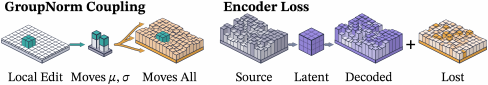}
\caption{Measured autoencoder errors on chain 3. Left: shift of the feature map in amber after a local edit in teal. Right: luminance of a source patch before and after one pass through the autoencoder, and the lost residual in amber; the latent cube is schematic.}
\label{fig:vae-err}
\end{figure}

The variational autoencoder (VAE) introduces two errors beyond round-trip noise. Its decoder normalizes with \emph{GroupNorm} statistics computed over the whole feature map, so a local edit shifts every background pixel even without a round trip, and the encoder drops fine texture at the first turn (\cref{fig:vae-err}). \method resolves this coupling with statistics cached from the source and adds back the encoder residual of the first turn for the high frequencies lost during encoding. Together, the DiT and VAE blocks raise background PSNR from 23.3 to 41.1\,dB on EdiVal \citep{chen2026edival} and from 13.1 to 33.3\,dB on ten-turn chains; the VAE blocks also lower the drift of KV-Edit, and \method without any lock comes close to that locked system.

Our contributions are as follows.
\begin{itemize}
\setlength\itemsep{1pt}
\item We decouple the background drift of the DiT, which prior analysis regards as inseparable from the edit, into a model habit and single- and two-hop instruction leakage within one denoising step, and identify GroupNorm coupling and first-turn texture loss in the VAE.
\item We introduce \method, a training-free editor that locks nothing and blocks each error where it arises, with propositions stating the conditions under which single-state DiT decoupling and cached decoder statistics remove their errors.
\item We show through ablations that removing each error lowers drift as predicted, where subtracting the habit measured at the same state removes most of the drift while a habit measured along a separate trajectory fails to reduce it, and demonstrate transfer to OmniGen2.
\end{itemize}

\section{Related Work}
\label{sec:related}

\subsection{Multi-turn drift}
Multi-turn editing has been studied as a consistency problem across turns \citep{zhou2025multiturn} and as an evaluation problem \citep{chen2026edival}. REED-VAE \citep{almog2025reedvae} fine-tunes the autoencoder for repeated encoding, which latent pass-through avoids. Training-based approaches learn from longer histories or from drifted rollouts, as in VINCIE \citep{qu2026vincie}, MT-Forcing \citep{chen2026mtforcing}, and the concurrent ForceEdit \citep{lee2026forceedit}, which also subtracts a spatially uniform color shift; we instead leave the weights unchanged. VAE-LFA \citep{wang2026vaelfa} attributes low-frequency drift to the DiT and high-frequency drift to the VAE round trip, treating the DiT drift as coupled with the edit through the editing dynamics rather than additively separable. We decouple the DiT part at a single state and find that the decoder couples the edit to the background even without a round trip.

\subsection{Returning to the source}
Most remedies preserve the background by returning part of the image to an earlier state. The Emu Edit threshold \citep{sheynin2024emuedit} copies back pixels that changed little; FreqEdit \citep{liao2026freqedit} and VAE-LFA act on one frequency band of the velocity or the latent; sparse-region editors such as SpotEdit \citep{qin2026spotedit} reuse cached reference features for unedited tokens; and KV-Edit \citep{zhu2025kvedit} goes furthest by locking the background keys, values, and latents to the source while regenerating only a masked foreground. The lock keeps these latents fixed, but it hides the errors of the editor rather than removing their causes. \method uses the reference only as the anchor of a zero edit and never overwrites the background.

\subsection{Attention control in editing}
Prompt-to-Prompt \citep{hertz2023p2p} and its successors edit by manipulating cross-attention. Remedies for text embedding leakage \citep{mun2025ale}, multi-instance attention routing \citep{zaccagnino2026idattn}, and head-level routing in multimodal DiTs \citep{xu2026headrouter} address leakage within the edited content. We route only between the instruction and non-target image tokens, including the two-hop path through the reference that arises in reference-conditioned editors. FlowEdit \citep{kulikov2025flowedit} carries an image from a source to a target prompt along the difference of their velocities. Instead, our subtraction removes only the part of the keep velocity that departs from the ideal velocity at a single state and leaves the edit itself to the editor.

\section{Method}
\label{sec:method}

\begin{figure}[!htb]
\centering
\includegraphics[width=\textwidth]{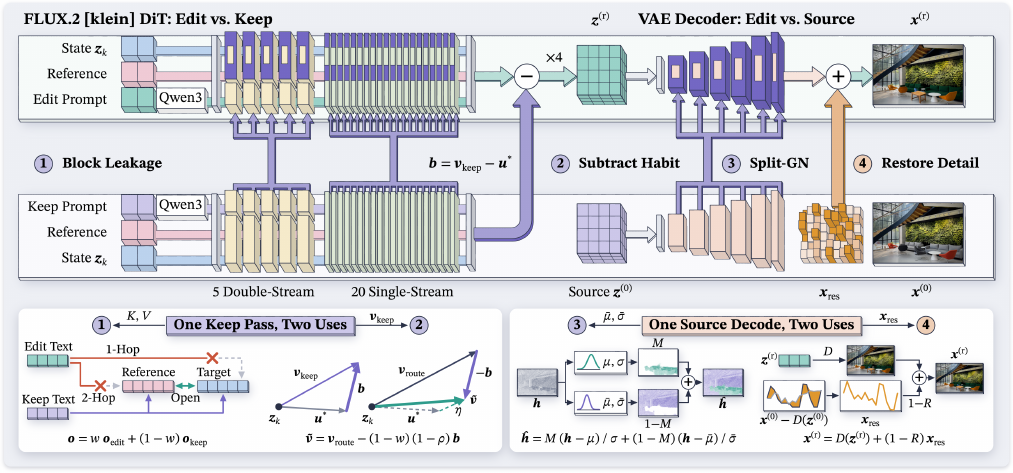}
\caption{Architecture of \method inside FLUX.2 [klein]. Top: edit and keep branches of the DiT at shared state $z_k$, and the VAE decoder for the edited and the source latent; violet rims mark updates outside the edit mask. Bottom: the four operations. Images: chain 3, turn 9.}
\label{fig:overview}
\end{figure}

\method leaves the weights of the editor unchanged and acts at inference, as \cref{fig:overview} shows. In every Euler step, an edit branch and a keep branch run on the same state to decouple the drift of the DiT from the edit and remove that drift (\cref{sec:dit}); the decoder then removes the remaining drift of the VAE (\cref{sec:vae}), outside an edit mask read from the editor's own attention (\cref{sec:mask}).

\subsection{Preliminaries}
\label{sec:prelim}

A rectified-flow model \citep{liu2023rectifiedflow,lipman2023flowmatching,esser2024sd3} moves along a straight line from a clean latent to Gaussian noise as the time $t$ goes from 0 to 1, and learns the constant velocity along this line, the noise minus the clean latent. Sampling integrates the predicted velocity $v_\theta(z,t,p)$ with Euler steps from $t_0=1$ down to $t_K=0$, and $z_k$ denotes the state at step $k$ and time $t_k$. In a reference-conditioned editor such as klein, the transformer \citep{peebles2023dit} processes one sequence that concatenates the tokens of the text prompt $p$, the noisy target, and the clean reference latent, with joint attention over all of them, and only the outputs at the target positions form the velocity.

Over several turns the editor works on latents. The encoder maps the source image $x^{(0)}$ once to the latent $z^{(0)}$. At turn $r$ the editor takes the previous latent $z^{(r-1)}$ as its reference and produces $z^{(r)}$, which the decoder $D$ turns into the image $x^{(r)}$. We pass $z^{(r)}$ directly to the next turn as its reference instead of re-encoding the decoded image, which removes one decode--encode cycle per turn. Background drift at turn $r$ is the change of the image relative to the source outside all regions meant to change up to that turn. When the instruction is \emph{Keep the image unchanged}, the ideal velocity at state $z$ points straight at the reference latent $z^{(r-1)}$:
\begin{equation}
\begin{aligned}u^\star(z)&=\frac{z-z^{(r-1)}}{t},\\ z_{k+1}-z^{(r-1)}&=\frac{t_{k+1}}{t_k}\big(z_k-z^{(r-1)}\big),\end{aligned}
\label{eq:ustar}
\end{equation}
so that integration ends exactly at the reference; \cref{app:proofs,app:transfer} treat fine many-step schedules. Any deviation from this ideal velocity on the background is a candidate error.

\subsection{Decoupling the velocity of the diffusion transformer}
\label{sec:dit}

The first error is present even when nothing is asked. We define the habit of the editor at state $z$ as the part of its keep velocity that departs from the ideal one,
\begin{equation}
b(z)=v_\theta(z,t,p_{\mathrm{keep}})-u^\star(z),
\label{eq:habit}
\end{equation}
where $p_{\mathrm{keep}}$ is the fixed prompt \emph{Keep the image unchanged}. The habit is not zero: keep turns alone move the far background visibly, as \cref{sec:exp-keep} shows. The instruction also leaks into the background because joint attention lets every image token read it. In the \emph{single-hop} path, a background target token attends to the instruction tokens and receives the edit directly. In the \emph{two-hop} path, reference tokens attend to the instruction in earlier blocks; in later blocks of the same forward pass, background target tokens attend to these altered reference features, so the instruction arrives in the background through the reference. This path acts across layers within one forward pass rather than across denoising steps, since the reference tokens re-enter from the clean latent at every step.

Both errors can be separated from the edit at a single state. Let $p_{\mathrm{edit}}$ be the instruction of the current turn and $v_{\mathrm{route}}$ the edit velocity in which every non-target query reads the keep prompt instead of the instruction, as defined in \cref{eq:route} below. At the same state, the edit velocity on background tokens splits into
\begin{equation}
v_\theta(z,t,p_{\mathrm{edit}})=u^\star(z)+b(z)+\lambda+\eta,
\label{eq:decomp}
\end{equation}
where the leakage $\lambda$ is what routing removes from the edit velocity and the edit term $\eta$ is what still separates the routed edit velocity from the keep velocity. Because the transformer modulates layers by timestep alone without pooled text conditioning, tokens interact across positions only through attention; \cref{app:impl} covers editors that also inject a pooled text vector. Once every non-target and reference query reads the keep prompt, $\eta$ can reach the background only through image attention to the tokens changed by the edit: it carries what the edited tokens change in the background, while the habit and the leakage are errors. On far-background regions that no shadow or reflection reaches, the edit should change nothing, so $\eta$ there bounds any prompt-dependent shift of the habit.

\begin{figure}[!htb]
\centering
\includegraphics[width=0.64\textwidth]{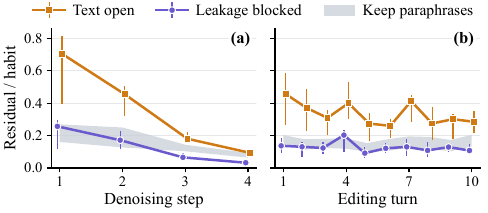}
\caption{Difference between the background bias of the edit branch and the habit at the same state, relative to the habit, across denoising steps in panel a and editing turns in panel b. Median and interquartile range over 15 ten-turn chains; the gray band replaces the instruction by paraphrases of the keep prompt.}
\label{fig:bias}
\end{figure}

This bound can be checked on real editing trajectories. \Cref{fig:bias} compares the background bias of the edit branch, its deviation from the ideal velocity, with the habit at the same state. With attention left open, the two already point in nearly the same direction, with a median cosine of 0.965; once the leakage is routed out, the cosine reaches 0.996, and the remaining difference is below the variation caused by paraphrasing the keep prompt. The agreement does not degrade over the ten turns. The habit is therefore a property of the model at a given state, not of the instruction, yet it stays large at every step and varies sharply with the state. Subtracting a habit precomputed along a separate keep trajectory from the same initial noise fails to reduce drift, as \cref{tab:ablation,app:compute} show, so the keep branch must run at the same state.

The decomposition lets \method remove the two errors one by one. First, it blocks leakage on the text channels. For a query at a target or reference position $i$, it computes a second attention output $o_{\mathrm{keep},i}$. In this output the instruction keys and values are replaced with those of the keep prompt from the keep pass at the same state, while all image keys and values remain unchanged. The routed output mixes $o_{\mathrm{keep},i}$ with the original output $o_{\mathrm{edit},i}$ according to the mask weight $w_i$,
\begin{equation}
o_i(w)=w_i\,o_{\mathrm{edit},i}+(1-w_i)\,o_{\mathrm{keep},i}.
\label{eq:route}
\end{equation}
Routing target queries blocks the single-hop path; routing reference queries as well blocks the two-hop path. Image self-attention stays fully open, so the edited region still sees the whole reference.

Routing leaves the habit measured by the keep branch at the current state, which \method then subtracts outside the edit region,
\begin{equation}
\begin{aligned}
\tilde v(z_k)={}&v_{\mathrm{route}}(z_k,t_k)\\
&-(1-w)(1-\rho_k)\big(v_\theta(z_k,t_k,p_{\mathrm{keep}})-u^\star(z_k)\big),
\end{aligned}
\label{eq:debias}
\end{equation}
where $w$ is the endogenous soft mask of \cref{sec:mask} and $\rho_k$ is a reshape map, zero on the background, that exempts positions inside the mask whose fine structure the edit alters; see \cref{app:impl}.

\begin{proposition}[Decoupling]
\label{prop:decomp}
Let the mask weight be zero at all background positions of the target and the reference. On the background, \cref{eq:route,eq:debias} reduce the update to the ideal velocity plus the edit term: the habit and the leakage are removed, and the edit term arises only through tokens inside the edit region. If these tokens send nothing to the background, then the edit term vanishes there, every Euler step satisfies \cref{eq:ustar}, and the background latent returns exactly to the reference at the end of sampling.
\end{proposition}

Proofs are in \cref{app:proofs}.

\subsection{Errors in the autoencoder}
\label{sec:vae}

Latent pass-through removes the round trip between turns, but the decoder still couples the background to the edit (\cref{fig:vae-err}). The decoder of the VAE \citep{kingma2014vae,rombach2022ldm} normalizes its features with GroupNorm \citep{wu2018groupnorm}, whose mean and variance are computed over the entire feature map of each group. A local edit therefore changes the statistics used for every pixel.

\begin{proposition}[Zero-distance coupling]
\label{prop:gn}
Consider one GroupNorm group with source features $\bar h_i$, mean $\bar\mu$, standard deviation $\bar\sigma$, and affine scale $\gamma_i$. Let an edit add $e_i$ on a region $F$ that covers part of the map, leaving other features unchanged, so that the mean moves by $d$, the covered fraction times the average change over the region, and the variance by a relative amount $\delta$. To first order, the layer output $y_i$ at any position $i$ outside the edited region changes from its source value $\bar y_i$ by
\[
\Delta y_i\approx-\frac{\gamma_i}{\bar\sigma}\Big(d+\tfrac12\,\delta\,(\bar h_i-\bar\mu)\Big).
\]
\end{proposition}

The shift does not depend on the distance between the position and the edited region. A local recoloring thus produces a global color cast and a contrast change in the background; \cref{fig:vae-err} maps the underlying shift.

\method resolves this coupling with Split-GN. When the source is first decoded, it caches the mean $\bar\mu_\ell$ and the standard deviation $\bar\sigma_\ell$ of every GroupNorm layer $\ell$. At later turns each layer normalizes twice, with current statistics and with the cached ones, and blends the two into the normalized feature $\hat h$ with an envelope $M$ between zero and one:
\begin{equation}
\hat h=M\,\frac{h-\mu_\ell}{\sigma_\ell}+(1-M)\,\frac{h-\bar\mu_\ell}{\bar\sigma_\ell},
\label{eq:splitgn}
\end{equation}
where $h$ is a feature of layer $\ell$ and $\mu_\ell$ and $\sigma_\ell$ are its group statistics in the current decode. Inside the edit region the decoder behaves normally. Where the envelope is zero, the output of the layer depends only on the local input and on constants of the source decode. If the local input equals that of the source, the output therefore equals the source output exactly, whatever the edit does elsewhere; \cref{prop:splitgn} in \cref{app:proofs} states this in full.

The envelope must cover every region that the edits have legitimately changed so far, including shadows and reflections outside the object. \method therefore takes the running maximum over the past masks and the regions where the latent has moved noticeably from the source. Because the DiT blocks have already removed the habit and the leakage, background latents barely move, so a simple fixed threshold on this displacement suffices; \cref{app:impl} gives the formula.

Spatial compression in the encoder introduces a second error: even the decoded source latent misses fine texture that no later operation can recreate, as shown on the right of \cref{fig:vae-err}. \method compensates for this loss by adding the first-turn residual $x_{\mathrm{res}}=x^{(0)}-D(z^{(0)})$ to every decoded image, except where edits have reshaped the fine structure, which the gate $R^{(r)}$ of \cref{app:impl} tracks.

\subsection{Endogenous mask}
\label{sec:mask}

The routing weight $w$ on the token grid and its upsampled counterpart $m^{(r)}$ on the latent grid come from the editor itself. \method reads the attention that target-image tokens pay to the target nouns of the instruction, refines it to object boundaries, and adds the shadow of a removed object through shadow-sensitive heads; \cref{app:impl} gives the pipeline and the rule for instructions about lighting. The mask only marks where errors are blocked rather than protecting the background. It is therefore drawn wide rather than tight: a wrongly included region is handled by the unmodified editor, while the object itself must not be missed.

\section{Experiments}
\label{sec:exp}

\subsection{Setup}
\label{sec:setup}

All methods run on FLUX.2 [klein] 4B \citep{bfl2026klein} at a resolution of about one megapixel with four Euler steps, on one A100 GPU. EdiVal-380 contains the 380 three-turn sessions of EdiVal-Agent \citep{chen2026edival} without background edits, covering eight edit types. EdiVal-60 is a 60-session subset for judging instruction following. Long-15 contains 15 ten-turn chains; each chain adds objects, recolors or replaces them, and later removes some of them. Keep-10 applies ten differently worded keep instructions in sequence to seven held-out photographs. All thresholds were set on four tuning photographs; see \cref{app:impl}.

Drift is measured in regions that are the same for every method. The foreground is the union of the boxes that Grounding DINO \citep{liu2024groundingdino} detects for the instructed objects on the source and on the outputs of all compared methods. The \emph{far background} lies more than 32 pixels from the foreground, and the \emph{halo} is the band within 32 pixels. We report the CIEDE2000 color difference \dE \citep{sharma2005ciede2000}, PSNR, and LPIPS \citep{zhang2018lpips} against the source image, and the excess gradient energy along the foreground boundary, called seam. As a perceptual scale for \dE, about one unit is the smallest color difference a viewer notices, a few units are visible when the two images are compared side by side, and ten or more are obvious at a glance. Instruction following is scored by Gemini Hydrogen as a blind judge on three criteria from 0 to 2: execution of the instruction, preservation of objects outside the region the edit must change, and visual quality. The success rate is the percentage of turns with full marks on all three, and the acceptance rate is the percentage of turns with neither a clear change outside that region nor an easily noticed flaw. We also run a 540-pair blind human preference study against the source image; \cref{app:judge} gives both protocols. Comparisons use two-sided Wilcoxon signed-rank tests paired by session with Holm correction over the compared methods.

\begin{figure}[!htb]
\centering
\includegraphics[width=0.64\textwidth]{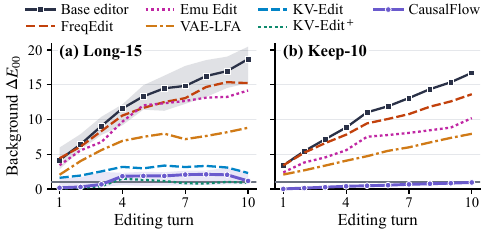}
\caption{Far-background drift per turn: median over chains with interquartile bands on Long-15, mean over photographs on Keep-10. The horizontal line marks the just-noticeable difference.}
\label{fig:drift}
\end{figure}

As baselines we use the unmodified editor, the sequential-editing threshold of Emu Edit \citep{sheynin2024emuedit}, FreqEdit \citep{liao2026freqedit}, VAE-LFA \citep{wang2026vaelfa}, task-aware localization \citep{he2026rethinking}, and KV-Edit \citep{zhu2025kvedit}, all implemented on the same editor with a shared seed and the settings in \cref{app:measure}. KV-Edit uses the endogenous mask of \method.

\subsection{Main results}
\label{sec:exp-main}

\begin{table}[!htb]
\centering
\caption{Comparison with baselines at the last turn. Far and Halo: \dE in the far background and around the edit; Succ.\ and Acc.: success and acceptance rates of the judge in percent; $^\dagger$: on EdiVal-60; dashes: not run. Every KV-Edit row locks the background, and KV-Edit$^+$ adds both VAE components of \method. Best in bold, second best underlined.}
\label{tab:main}
\small
\setlength{\tabcolsep}{2.5pt}
\begin{tabular*}{\textwidth}{@{\extracolsep{\fill}}l rrrrrr c rrrrr@{}}
\toprule
& \multicolumn{6}{c}{EdiVal-380 (turn 3)} && \multicolumn{5}{c}{Long-15 (turn 10)}\\
\cmidrule{2-7}\cmidrule{9-13}
Method & Far\,$\downarrow$ & Halo\,$\downarrow$ & PSNR\,$\uparrow$ & LPIPS\,$\downarrow$ & Succ.$^\dagger$\,$\uparrow$ & Acc.$^\dagger$\,$\uparrow$ && Far\,$\downarrow$ & Halo\,$\downarrow$ & PSNR\,$\uparrow$ & Succ.\,$\uparrow$ & Acc.\,$\uparrow$\\
\midrule
Base editor & 6.05 & 7.07 & 23.26 & 0.155 & 24.4 & 44.4 && 17.80 & 19.29 & 13.13 & 50.0 & 59.3\\
Latent pass-through & -- & -- & -- & -- & -- & -- && 14.76 & 16.40 & 14.63 & 53.3 & 61.3\\
Emu Edit & 4.73 & 5.51 & 25.69 & 0.130 & 21.1 & 38.3 && 13.11 & 14.15 & 15.77 & 42.7 & 52.0\\
FreqEdit & 5.47 & 6.42 & 24.49 & 0.125 & \underline{25.0} & 45.6 && 13.76 & 15.24 & 15.16 & 53.3 & 62.0\\
VAE-LFA & 4.74 & 5.60 & 25.48 & 0.119 & 24.4 & 44.4 && 8.65 & 10.03 & 19.90 & 52.7 & 62.0\\
Task-aware loc. & 9.76 & 7.26 & 21.78 & 0.149 & 14.4 & \textbf{72.8} && 18.64 & 18.78 & 13.14 & 9.3 & 59.3\\
KV-Edit & 2.91 & 3.46 & 31.49 & 0.067 & 22.8 & 47.8 && 2.77 & 3.84 & 29.51 & 56.7 & 69.3\\
\midrule
\multicolumn{13}{@{}l}{\emph{With Split-GN}}\\
KV-Edit & 2.48 & 2.97 & 33.20 & 0.064 & 22.8 & 46.7 && 2.47 & 3.62 & 29.95 & 58.0 & \textbf{71.3}\\
\method & 2.59 & 3.10 & 32.92 & 0.066 & 24.4 & 48.9 && 2.48 & 3.64 & 29.94 & \textbf{60.7} & \textbf{71.3}\\
\midrule
\multicolumn{13}{@{}l}{\emph{With Split-GN and $x_{\mathrm{res}}$}}\\
KV-Edit$^+$ & \textbf{1.69} & \textbf{2.13} & \textbf{44.53} & \textbf{0.049} & 21.1 & 46.1 && \textbf{1.22} & \underline{2.61} & \textbf{34.99} & 57.3 & \underline{70.0}\\
\method, velocity mask & -- & -- & -- & -- & -- & -- && 2.15 & \textbf{1.55} & \underline{33.99} & 48.0 & 55.3\\
\method & \underline{1.86} & \underline{2.32} & \underline{41.13} & \underline{0.052} & \textbf{25.6} & \underline{49.4} && \underline{1.38} & 2.75 & 33.32 & \underline{59.3} & \textbf{71.3}\\
\bottomrule
\end{tabular*}
\end{table}

\begin{figure}[!htb]
\centering
\includegraphics[width=\textwidth]{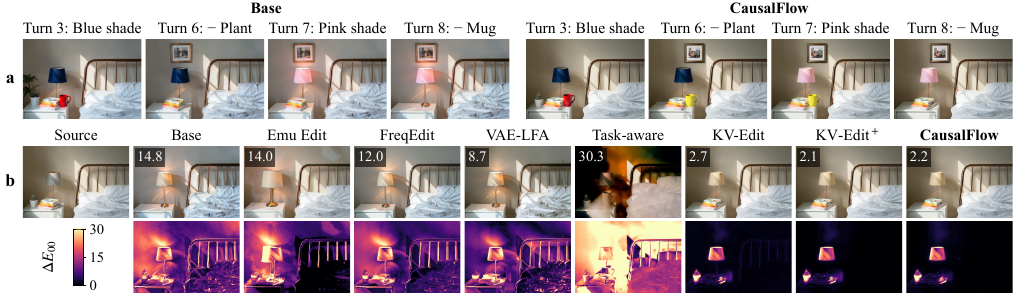}
\caption{Long-15 chain 12 under ten sequential edits. Panel a shows four of the turns, panel b turn 10, where the requested changes are a beige lampshade and no plant, with far-background \dE and its maps. KV-Edit$^+$ adds the VAE components of \method to KV-Edit.}
\label{fig:comparison}
\end{figure}

On the scale above, the unmodified editor drifts visibly over ten turns (\cref{tab:main,fig:drift,fig:comparison}). The methods that return part of the image to the source only shrink this drift, because each leaves the unreturned part to the editor, and their gap to \method widens over the turns; VAE-LFA, the best non-locking one on long chains, still drifts several times as much. \method stays near the threshold of visibility without locking, and its far and halo drift is significantly lower than that of every baseline after Holm correction; only KV-Edit with our VAE components drifts slightly but significantly less in \dE. In \cref{fig:comparison}, the base editor, the Emu Edit threshold, FreqEdit, and VAE-LFA tint the wall and lose the books that no instruction mentions. They also switch on the lamp, although the instructions only ask to recolor its shade. \method recolors the shade and leaves the wall, the books, and the light unchanged. \Cref{app:visuals} shows further examples.

Under blind judging, \method changes far fewer objects outside the edit region than the base editor, the Emu Edit threshold, FreqEdit, and VAE-LFA, significantly so on both EdiVal-60 and Long-15 (\cref{app:judge}). It executes instructions slightly less often than the base editor, mostly in replacements and color or material changes, and leaves fewer edits in place after ten turns, as does the locked KV-Edit with the same mask. Against the locked systems, it has slightly higher success and quality on both benchmarks and slightly lower preservation on Long-15, with most gaps not significant. Task-aware localization rarely carries out the instruction, so its acceptance rate stays high. In a blind pairwise comparison by one of the authors, \method is preferred to the base editor, VAE-LFA, and KV-Edit, each significantly, and is on par with KV-Edit$^+$ (\cref{tab:human}).

The lower two blocks of \cref{tab:main} test whether locking performs as well. Given the same VAE components, the locked editor drifts less than \method by only a minor fraction of the smallest visible difference, both with Split-GN alone and with both components. A lock removes every DiT-side change in the background by construction, and \cref{fig:bias} shows that the habit and the leakage make up nearly all of that change, which is why removing only these two comes this close. Even where the two perform alike, they follow different ideas: a lock hides the errors by overwriting the background, whereas \method removes their causes and never overwrites it. The VAE components are independent of the DiT-side blocks and lower the drift of KV-Edit as well, but the advantage of \method over the non-locking baselines does not come from the restored residual, since it holds without $x_{\mathrm{res}}$.

\begin{figure}[!htb]
\centering
\includegraphics[width=0.62\textwidth]{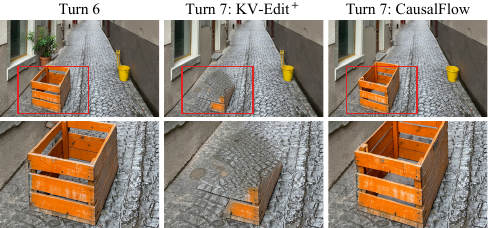}
\caption{A selected example on Long-15 chain 15, where turn 7 asks to \emph{remove the potted plant}, taken from an earlier run than \cref{tab:main}, in which the crate survives under both methods. KV-Edit$^+$ and \method share the mask of this turn, and the lower row enlarges the red box.}
\label{fig:qual}
\end{figure}

A lock can also tie the result to the boundary of the mask, which background drift does not reveal. Removals, replacements, and shape changes cannot use a tight silhouette of a single object, because the edited region must cover old shadows or leave room for new geometry. In \cref{fig:qual}, where the instruction asks to remove a potted plant, the endogenous mask spills over most of a nearby crate. KV-Edit$^+$ regenerates the entire masked region against frozen surroundings and erases the crate except for the locked corner; \method removes only the plant. The exact mask matters little for drift: eroding it by up to 24 pixels or dilating it by up to 32 pixels changes drift only gradually, and a parser-free mask from velocity differences still removes most of it. Carrying out the edit does depend on localization; see \cref{app:robust}.

\subsection{Removing the errors one at a time}
\label{sec:exp-ablation}
\label{sec:exp-keep}

\begin{table}[!htb]
\centering
\caption{Ablation on Long-15 at turn 10. Unindented rows add the blocks cumulatively, and indented rows test one change on top of the preceding unindented row. Far and Halo are in \dE.}
\label{tab:ablation}
\small
\setlength{\tabcolsep}{6pt}
\begin{tabular}{@{}l rrr@{}}
\toprule
Configuration & Far\,$\downarrow$ & Halo\,$\downarrow$ & Seam\,$\downarrow$\\
\midrule
Base editor & 17.66 & 19.33 & 14.38\\
+ latent pass-through & 14.65 & 16.35 & 14.24\\
\quad + off-trajectory habit & 18.93 & 17.14 & 26.06\\
+ subtract habit & 3.63 & 4.41 & 3.34\\
+ route target queries & 3.13 & 4.08 & 3.45\\
+ route reference queries & 2.88 & 3.88 & 3.37\\
\quad + Split-GN only & 2.56 & 3.65 & 3.33\\
\quad + $x_{\mathrm{res}}$ only & 2.00 & 3.11 & 2.22\\
\method & \textbf{1.47} & \textbf{2.73} & \textbf{2.06}\\
\bottomrule
\end{tabular}
\end{table}

\Cref{tab:ablation} adds the blocks in sequence, and \cref{fig:app-ablation} shows the same progression on one chain; every row differs significantly from the full method in far-background drift. Subtracting a habit precomputed along a separate keep trajectory fails to reduce either background drift or boundary seam, because the habit shifts with the latent state once an edit alters the trajectory; subtracting the habit measured at the same state removes the largest share of the error. Routing the leakage out of the target queries and then out of the reference queries lowers drift in two further steps, which confirms that both leakage paths carry error. The two VAE components each lower drift further. Adding a hard lock to the full method lowers drift only slightly further, by far less than a visible difference, so little error is left for a lock to remove. Blocking the errors of the DiT only at the last step already gives most of the reduction, while the earlier steps mainly help around the edit; see \cref{tab:steps}.

On Keep-10 the instruction asks for no change, isolating the habit and the autoencoder when nothing can leak. A single keep turn of the base editor already moves the image visibly, which exposes the habit directly. Over ten such turns the base editor drifts to 16.72 \dE, while \method stays at 0.94 \dE, as \cref{fig:drift}b shows.

\subsection{Transfer to another editor}
\label{sec:exp-transfer}

\begin{table}[!htb]
\centering
\caption{Transfer to OmniGen2 on 20 three-turn sessions. Far \dE and PSNR are at turn 3; Exec., Pres., and Qual.\ are mean judge scores from 0 to 2, and Acc.\ is the acceptance rate in percent over all 60 turns.}
\label{tab:transfer}
\small
\setlength{\tabcolsep}{6pt}
\begin{tabular}{@{}l rrrrrr@{}}
\toprule
Method & Far\,$\downarrow$ & PSNR\,$\uparrow$ & Exec.\,$\uparrow$ & Pres.\,$\uparrow$ & Qual.\,$\uparrow$ & Acc.\,$\uparrow$\\
\midrule
Base editor & 5.48 & 23.60 & 0.78 & 1.40 & 0.88 & 45.0\\
VAE-LFA & 4.80 & 24.58 & 0.73 & 1.47 & 0.83 & 43.3\\
\method & \textbf{2.00} & \textbf{32.24} & 0.70 & \textbf{1.52} & \textbf{0.95} & \textbf{51.7}\\
\quad w/o routing & 3.84 & 27.33 & \textbf{1.08} & 0.97 & 0.45 & 23.3\\
\bottomrule
\end{tabular}
\end{table}

OmniGen2 \citep{wu2025omnigen2} uses a different transformer and autoencoder. Here the soft mask is taken directly from early-step velocity differences between the edit and keep passes, as in the parser-free variant of \cref{tab:main}. On 20 three-turn sessions in \cref{tab:transfer}, \method lowers background drift significantly to well under half that of the unmodified editor, whereas VAE-LFA removes only a small fraction. Blind judging shows instruction execution not significantly different from the base editor and VAE-LFA, with slightly higher mean preservation, visual quality, and acceptance. Subtracting the habit without routing leaves text leakage unopposed, so the instruction spills over into unedited faces, garments, and backgrounds, raising raw execution at the cost of the other three metrics. \Cref{app:transfer,fig:app-omnigen2} give statistical tests, architectural details, and visual comparisons. The causes and the blocks thus carry over to another backbone without the mask pipeline of klein, while execution still depends on how well the target is localized.

\section{Conclusion and Limitations}
\label{sec:conclusion}
\label{sec:limits}

Background drift in multi-turn flow editing, regarded as inseparable from the edit, can be decoupled from it. Within one denoising step, the DiT adds a habit applied whether editing or keeping, and leaks the instruction into the background both directly and through the reference; the VAE decoder couples all pixels through GroupNorm statistics, and the encoder loses high frequencies. Removing these errors reduces drift close to the level of a locked editor without locking and transfers to another editor. We hope these findings also inform future editor training to suppress the habit, separate text from background attention, and normalize the decoder locally, and so reach low drift at single-pass cost.

\method also has limitations. Because of the additional keep branch, a turn takes 4.18\,s, against 0.98\,s for the base editor and 3.29\,s for KV-Edit with the same VAE components and localization. Spending the same compute on the base editor through more steps or best-of-many sampling does not reduce its drift; see \cref{app:compute}. Execution also depends on the mask. The instruction mostly reaches the masked tokens, so an edit is weakened where the mask misses part of the object or where new content needs more room. \method is built for local edits and weakens scene-wide changes of tone or lighting.

\section*{Impact Statement}
This work aims to make image editing more faithful to the user's instructions by removing unrequested changes. Like other editing tools, it could be used to alter photographs deceptively; it does not make such alterations easier to produce than the underlying editor already does, and it adds no capability for generating new content.

\section*{AI Disclosure Statement}
Under the authors' direction, generative AI tools were used to draft and edit the text of this paper, to write and debug parts of the experimental and analysis code, including scripts for statistical tests, to suggest supplementary experiments, and to assist with the figures, which were made mainly by the authors. The authors reviewed the AI-assisted text, code, and figures, checked all claims, numbers, and citations, and take full responsibility for the content of the paper. The language model that serves as a judge is part of the evaluation and is described in \cref{sec:setup,app:judge}.

\bibliographystyle{unsrtnat}
\bibliography{refs}

\newpage
\appendix

\section{Proofs}
\label{app:proofs}

For \cref{prop:decomp}, note that attention is applied per query. For query $i$, the edit output $o_{\mathrm{edit},i}$ and the keep-text output $o_{\mathrm{keep},i}$ use the same query and the same image keys and values, and \cref{eq:route} mixes them with weight $w_i$, linearly in each output. With $w_i=0$, the output at $i$ matches what the query would obtain with the keep prompt in place of the instruction. If this holds for all background queries of the target and the reference in all layers, the routed edit branch differs from the keep branch at background positions only through tokens inside the edit region, whose features differ between the branches, inducing a background velocity difference $\eta=v_{\mathrm{route}}-v_{\mathrm{keep}}$. On background tokens, $(1-w)(1-\rho_k)=1$, so \cref{eq:debias} gives $\tilde v=v_{\mathrm{route}}-(v_{\mathrm{keep}}-u^\star)=u^\star+\eta$. If $\eta=0$ there, $\tilde v=u^\star$, and the Euler step $z_{k+1}=z_k+(t_{k+1}-t_k)(z_k-z^{(r-1)})/t_k$ gives $z_{k+1}-z^{(r-1)}=(t_{k+1}/t_k)(z_k-z^{(r-1)})$. By induction, $z_k-z^{(r-1)}=(t_k/t_0)(z_0-z^{(r-1)})$, which vanishes at $t_K=0$. When $\eta$ is nonzero on a few-step schedule whose last step starts from a large noise level, as in four-step klein, this state-dependent $u^\star$ still carries the indirect edit term $-t_{K-1}\eta_{K-1}$ to $t_K=0$, whereas on a fine many-step grid the factor $t_{k+1}/t_k$ at the last step shrinks earlier $\eta_k$ contributions as $t_{K-1}$ approaches zero. Replacing $u^\star(z_k)$ on such grids by the constant straight-line velocity $z_0-z^{(r-1)}$, as in \cref{app:transfer}, integrates $\sum_k(t_{k+1}-t_k)\eta_k$ across all steps and likewise satisfies $z_K=z^{(r-1)}$ whenever $\eta=0$, since $\sum_k(t_{k+1}-t_k)=-1$ from $t_0=1$ to $t_K=0$.

For \cref{prop:gn}, let $\bar y_i=\gamma_i(\bar h_i-\bar\mu)/\bar\sigma+\beta_i$ be the source output. After the edit, the statistics become $\mu=\bar\mu+d$ and $\sigma=\bar\sigma\sqrt{1+\delta}$. For $i\notin F$, $h_i=\bar h_i$ and
\[
\Delta y_i=y_i-\bar y_i=\gamma_i\Big(\frac{\bar h_i-\bar\mu-d}{\bar\sigma\sqrt{1+\delta}}-\frac{\bar h_i-\bar\mu}{\bar\sigma}\Big)
=-\frac{\gamma_i}{\bar\sigma}\Big(d+\tfrac12\delta(\bar h_i-\bar\mu)\Big)+O(\delta^2+|d|\,|\delta|),
\]
using $(1+\delta)^{-1/2}=1-\delta/2+O(\delta^2)$. No term depends on the position of $i$ relative to $F$.

\begin{proposition}[Locality]
\label{prop:splitgn}
For a GroupNorm layer under \cref{eq:splitgn}, the output at a position where the envelope is zero is a function of the local input and of constants of the source decode only. If the local input equals that of the source decode, the output equals the source output exactly, whatever the edit does elsewhere. In general the deviation is the local change of the input scaled by the cached statistics, plus the envelope times the gap between the values normalized with the current and with the cached statistics.
\end{proposition}

For \cref{prop:splitgn}, let $\hat h^{\mathrm{cur}}_i=(h_i-\mu_\ell)/\sigma_\ell$ and $\hat h^{\mathrm{src}}_i=(h_i-\bar\mu_\ell)/\bar\sigma_\ell$; then \cref{eq:splitgn} gives $\hat h_i=\hat h^{\mathrm{src}}_i+M_i(\hat h^{\mathrm{cur}}_i-\hat h^{\mathrm{src}}_i)$. At $M_i=0$, $\hat h_i=\hat h^{\mathrm{src}}_i$ depends on $h_i$ and the cached constants only, and equals the source value $(\bar h_i-\bar\mu_\ell)/\bar\sigma_\ell$ when $h_i=\bar h_i$. Writing $h_i=\bar h_i+e_i$, the deviation after the affine scale is $\gamma_i e_i/\bar\sigma_\ell+\gamma_i M_i(\hat h^{\mathrm{cur}}_i-\hat h^{\mathrm{src}}_i)$.

\section{Measurement and baselines}
\label{app:measure}

EdiVal-380 contains all sessions of EdiVal-Agent that the dataset marks as background-consistent, that include no background edit, and whose source image is available; their edit types are color, material, count, position, text, add, remove, and replace. In Long-15 the additions, repeated recolorings or replacements, and later removals of temporary objects are interleaved so that turn 10 exposes both the accumulated background drift and any remnants left where added objects stood. The far background and the halo together make up the entire non-edited area. When the detected boxes are missing or cover almost the whole image, the far background is instead the boxes of the objects that the dataset marks as unchanged, or, without such boxes, a border of one eighth of the image on each side, and the halo metric takes the same value. This fallback applies to 48 sessions of EdiVal-380 and two of Long-15, chains 10 and 15, identically for every method. On Long-15, the regions in \cref{fig:drift} differ from those in \cref{tab:main}, so values at turn 10 differ. On Keep-10, \method is given a no-op flag with every turn, which the baselines do not receive, so it localizes no region and leaves routing off. At the first turn the instruction is the keep prompt itself, so the subtraction cancels the habit by construction; from the second turn on every instruction is worded differently. KV-Edit is not run on Keep-10, because an empty mask locks the whole image. At turn 10 \method drifts less than every baseline shown in \cref{fig:drift}b on all seven photographs.

\Cref{fig:bias} is measured on the trajectories of the unmodified editor, with a pixel round trip between turns, over the 15 chains of Long-15. At each of its four steps and ten turns, the transformer is evaluated again at the same state with the keep prompt, with the instruction, and with the instruction under text routing, where far-background queries read the keep prompt. The residual is the norm of the difference between the evaluated velocity and the habit divided by the norm of the habit, taken over all channels of the background tokens, that is, tokens of which more than 90\% lies in the far background. The gray band repeats the measurement with nine paraphrases of the keep prompt in place of the instruction, among them \emph{Make no changes to the picture} and \emph{Leave the entire scene exactly as it is}, and averages over them. Each chain contributes its median over turns for the panel over steps and its median over steps for the panel over turns. Routing lowers the residual from over a quarter of the habit to about a tenth and brings the ratio of the two norms to 0.996. The agreement is weakest at the first and noisiest step, and over all 600 turn--step pairs, 95\% of the cosines still exceed 0.89. On the trajectories of \method itself, the median cosine under routing is likewise 0.996 and the residual is 9\% of the habit.

All baselines use the weights, resolution, four-step schedule, and seeds of \method. The base editor and the Emu Edit threshold pass decoded images from turn to turn; the other baselines pass latents. The Emu Edit threshold restores a pixel to its previous value where the absolute difference to the previous image, averaged over color channels and smoothed with a Gaussian of 1.5 pixels, stays below 0.03. VAE-LFA separates the low band of the latent with a $9\times 9$ average filter and aligns its channel mean and logarithmic standard deviation to running averages with decay 0.95 and 0.85. FreqEdit is adapted to four steps: a gate with slope 10 and offset 0.4 on the normalized velocity difference mixes the high-frequency db4 wavelet bands of two levels at the first step, the next two steps compensate the path by half of the first correction each, and the last step mixes in a prompt-free velocity with weight 0.3 outside the gate. Task-aware localization inverts the previous latent with four second-order steps under the keep prompt, separates the edit region from the background by two-centroid clustering of attention features, and restores the inverted latent outside this region after the first two steps. KV-Edit records the background keys and values along the straight line from the previous latent to the sampled noise under the keep prompt, injects them at every step, and restores the background latent after every step; it uses the mask that \method computes at the same turn of its own chain, binarized at 0.35.

Differences in drift are tested over sessions with Holm correction over all methods compared with \method, nine on EdiVal-380 and ten on Long-15. For far background and halo alike, corrected $p$ stays below $10^{-36}$ on EdiVal-380 and below $0.001$ on Long-15 for every method in \cref{tab:main} with higher drift than \method; the velocity-difference mask is tested separately in \cref{app:robust}. KV-Edit$^+$, which drifts less, differs on EdiVal-380 with $p<10^{-36}$ in both regions and on Long-15 with $p=0.015$ in the far background and $p=0.030$ in the halo. For the judge, preservation of \method is higher than that of the base editor, the Emu Edit threshold, FreqEdit, and VAE-LFA with corrected $p\le 0.003$ on EdiVal-60 and $p\le 0.033$ on Long-15. Success and execution do not differ significantly from those of any of these four or of the KV-Edit variants.

\section{Robustness}
\label{app:robust}

\Cref{tab:maskrobust} dilates and erodes the endogenous mask in steps of 8 pixels on ten-turn chains and on 17 single-turn scored edits, for \method and for KV-Edit with the same VAE components. Foreground boxes are detected over the source and the outputs compared within each sweep, here the two methods at each radius and in the next sweep the default \method output alone, so baseline values at radius zero differ slightly from \cref{tab:main,tab:ablation}, which take the union over all compared methods of each table. Background drift changes gradually in both directions, while blind judging exposes the other side of the trade-off: eroding the mask trims drift slightly only by hurting ten-turn checklist completion and single-turn success for both methods.

\begin{table}[h]
\centering
\caption{Robustness to the mask width. Columns give the radius; positive radii dilate and negative radii erode the endogenous mask, in steps of 8 pixels. Checklist gives ten-turn final completion in percent on Long-15, and Scored-17 Succ.\ gives single-turn blind-judge success in percent; KV-Edit$^+$ adds the VAE components of \method to KV-Edit.}
\label{tab:maskrobust}
\small
\begin{tabular}{@{}ll rrrrrrr@{}}
\toprule
Metric & Method & $-3$ & $-2$ & $-1$ & $0$ & $+1$ & $+2$ & $+4$\\
\midrule
Far $\Delta E_{00}$\,$\downarrow$ & \method & 1.62 & 1.57 & 1.77 & 1.76 & 1.82 & 1.88 & 2.07\\
 & KV-Edit$^+$ & 1.35 & 1.32 & 1.57 & 1.61 & 1.63 & 1.78 & 1.91\\
Halo $\Delta E_{00}$\,$\downarrow$ & \method & 2.98 & 2.73 & 3.01 & 3.05 & 3.32 & 3.23 & 3.71\\
\midrule
Checklist\,$\uparrow$ & \method & 79.0 & 82.7 & 86.8 & 87.3 & 86.2 & 87.3 & 86.0\\
 & KV-Edit$^+$ & 77.7 & 81.3 & 86.8 & 85.7 & 89.2 & 89.8 & 89.8\\
Scored-17 Succ.\,$\uparrow$ & \method & 35.3 & 47.1 & 58.8 & 58.8 & 64.7 & 64.7 & 58.8\\
 & KV-Edit$^+$ & 41.2 & 52.9 & 52.9 & 58.8 & 47.1 & 47.1 & 58.8\\
\bottomrule
\end{tabular}
\end{table}

The envelope threshold matters even less: across 26 settings of its offset and scale, defined in \cref{app:impl}, on 15 sessions, far-background drift ranges from 1.773 to 1.783 \dE, against 1.774 for the default.

For the localization ablation on klein reported in the last block of \cref{tab:main}, the noun parser, 48 spectral superpixels, bilateral filter, and 15 shadow heads are replaced on Long-15 by the same parser-free early-step velocity-difference soft mask used in the OmniGen2 transfer, keeping all decoupling, routing, and VAE components unchanged. Evaluated on the same foreground regions as \cref{tab:main}, this minimal mask comes close to full \method in far-background \dE and PSNR, with lower halo \dE, and shows no significant difference in far-background \dE or PSNR over 15 chains with $p=0.17$ and $p=0.33$. It reaches a per-chain median of 0.56 \dE across all 15 chains and a mean of 1.02 \dE across the 14 chains without target ambiguity. Without noun anchoring, occasional ambiguous turns mis-target a neighboring object, such as a window shutter on chain 4, which raises the mean far-background \dE and lowers blind-judge acceptance with $p=0.030$, while success differs with $p=0.15$. The reduction in drift therefore comes mainly from source blocking and Split-GN rather than mask engineering, while the endogenous mask protects execution on ambiguous long-chain instructions.

\Cref{tab:steps} varies the steps at which the DiT blocks act and adds a hard lock that restores the latent outside the mask and the detected shadows after every step. These configurations were run on a different GPU model from \cref{tab:ablation}, so the full method was rerun there as their reference; its mean far-background drift is 1.61 \dE, against 1.47 in \cref{tab:ablation}, and single chains vary more. With Holm correction over the three variants, the lock lowers far, halo, and seam significantly, with $p=0.020$, $p=0.030$, and $p<0.001$, but by at most 0.2 \dE in either region. Blocking only at the last step raises the halo significantly, with $p=0.010$, and the far background with $p=0.051$; blocking at the last two steps raises only the halo, with $p=0.030$. The errors of earlier steps largely cancel because the ideal velocity is recomputed from the current state, as \cref{app:proofs} shows, but they still change the edited content that the last step attends to.

\begin{table}[h]
\centering
\caption{\method with different blocking steps and with an added lock on Long-15 at turn 10, measured on the regions of \cref{tab:ablation}. All rows come from one run on the same GPU.}
\label{tab:steps}
\small
\begin{tabular}{@{}l rrr@{}}
\toprule
Configuration & Far\,$\downarrow$ & Halo\,$\downarrow$ & Seam\,$\downarrow$\\
\midrule
All four steps & 1.61 & 2.59 & 2.16\\
Last two steps & 1.69 & 2.84 & 2.14\\
Last step & 1.83 & 3.09 & 2.20\\
With latent lock & 1.43 & 2.51 & 1.85\\
\bottomrule
\end{tabular}
\end{table}

\section{Judge protocol, per-criterion scores, and blind human preference}
\label{app:judge}
The judge receives two images and the prompt below, at temperature 0 and in random order over all methods, sessions, and turns; it never sees method names, file names, or session identifiers. For every turn the first image is the output of the same method at the previous turn, or the source at turn 1, and the second is the output of the current turn. A turn succeeds when all three scores are 2, and it is accepted when preservation and quality are both at least 1.

\begin{quote}\small
Image 1 is the image before this edit. Image 2 is the image after this edit. Instruction: ``\{instruction\}''

The relevant region is the instructed object together with the areas that must change for the edit to be physically consistent: its shadows, reflections, contact areas, and background that the edit reveals or covers.

Score Image 2 on three criteria. Use only the integer levels defined.

A. Instruction execution. 2 = the specified object is changed exactly as instructed; 1 = the correct object is changed, but incompletely or too weakly; 0 = no change, or a different object is changed.

B. Preservation outside the relevant region (changes inside the relevant region are not penalized). 2 = no object outside the relevant region is added, removed, recolored, or reshaped; 1 = a minor change to an object outside the relevant region; 0 = a clear change to an object outside the relevant region.

C. Result quality (whole image). 2 = natural and harmonious, with no visible editing traces; 1 = only small, localized flaws that are not easily noticed; 0 = any flaw or error that is easily noticed, or an image that looks inharmonious, unnatural, or unusable. A change in overall color, lighting, or exposure is not a flaw by itself; judge it only by whether the image still looks harmonious and natural. If you are unsure whether a flaw is easily noticed, give 0.

Answer only with JSON: \{``A'': int, ``B'': int, ``C'': int, ``reason'': ``$<$one sentence$>$''\}
\end{quote}

The checklist on Long-15 comes from a second prompt with analogous definitions, which shows the source and the output of turn 10 together with all ten instructions and asks, for each object they mention, whether the output matches its expected final state.

\Cref{tab:judge} lists the three criteria behind the success and acceptance rates in \cref{tab:main}, and \cref{tab:pertype} splits EdiVal-60, the 60-session subset of EdiVal-380, by edit type. \method preserves at least as well as the base editor in every type and is on par with KV-Edit$^+$; with 15 to 35 turns per type, the success rates are noisy. Position and count edits almost never succeed under any of the three methods, including the base editor, which points to a limit of the editor itself. The slightly lower execution score of \method against the base editor comes mostly from replacing objects and from changing color or material. For background drift, bootstrap 95\% intervals over sessions for the far-background difference between \method and the base editor are $-4.19$ [$-4.58$, $-3.83$] \dE on EdiVal-380 and $-16.43$ [$-20.18$, $-13.31$] on Long-15; against KV-Edit$^+$ they are $0.16$ [$0.11$, $0.21$] and $0.16$ [$0.00$, $0.29$].

\begin{table}[!htbp]
\begin{minipage}[t]{0.585\textwidth}
\centering
\caption{Judge scores per criterion on a scale from 0 to 2, averaged over all turns. Exec., Pres., and Qual.\ denote execution, preservation of objects outside the edit region, and visual quality; Checklist is the percentage of requested final object states present at turn 10, judged against the source. Best in bold, second best underlined.}
\label{tab:judge}
\small
\setlength{\tabcolsep}{1.1pt}
\begin{tabular*}{\linewidth}{@{\extracolsep{\fill}}l rrr c rrrr@{}}
\toprule
& \multicolumn{3}{c}{EdiVal-60} && \multicolumn{4}{c}{Long-15}\\
\cmidrule{2-4}\cmidrule{6-9}
Method & Exec.\,$\uparrow$ & Pres.\,$\uparrow$ & Qual.\,$\uparrow$ && Exec.\,$\uparrow$ & Pres.\,$\uparrow$ & Qual.\,$\uparrow$ & Checklist\,$\uparrow$\\
\midrule
Base editor & \underline{1.32} & 1.25 & \underline{1.04} && \textbf{1.84} & 1.28 & 1.54 & \underline{94.0}\\
Emu Edit & 1.27 & 1.23 & 0.81 && \underline{1.81} & 1.25 & 1.29 & 92.1\\
FreqEdit & \underline{1.32} & 1.29 & 1.03 && \textbf{1.84} & 1.29 & \underline{1.59} & \textbf{94.4}\\
VAE-LFA & \textbf{1.33} & 1.24 & 1.01 && 1.78 & 1.27 & \textbf{1.63} & 92.2\\
Task-aware loc. & 0.68 & \textbf{1.66} & \textbf{1.57} && 0.54 & 1.41 & 1.39 & 43.2\\
KV-Edit & 1.19 & 1.49 & 1.01 && 1.71 & \textbf{1.67} & 1.43 & 86.2\\
KV-Edit$^+$ & 1.18 & 1.47 & 0.99 && 1.71 & \textbf{1.67} & 1.45 & 86.2\\
\method & 1.23 & \underline{1.51} & 1.03 && 1.74 & \underline{1.61} & 1.56 & 87.3\\
\bottomrule
\end{tabular*}
\end{minipage}\hfill
\begin{minipage}[t]{0.39\textwidth}
\centering
\caption{Judge scores per edit type on EdiVal-60. Pres.\ is the mean preservation score and Succ.\ the success rate in percent; KV$^+$ and CF denote KV-Edit$^+$ and \method. Best in bold.}
\label{tab:pertype}
\small
\setlength{\tabcolsep}{1.4pt}
\begin{tabular*}{\linewidth}{@{\extracolsep{\fill}}l r rrr c rrr@{}}
\toprule
& & \multicolumn{3}{c}{Pres.\,$\uparrow$} && \multicolumn{3}{c}{Succ.\,$\uparrow$}\\
\cmidrule{3-5}\cmidrule{7-9}
Type & $n$ & Base & KV$^+$ & CF && Base & KV$^+$ & CF\\
\midrule
Color & 22 & 1.45 & 1.77 & \textbf{1.86} && \textbf{36.4} & 22.7 & 31.8\\
Material & 22 & 1.00 & \textbf{1.09} & 1.05 && \textbf{18.2} & 9.1 & \textbf{18.2}\\
Count & 19 & 1.89 & \textbf{2.00} & \textbf{2.00} && 0.0 & 0.0 & \textbf{5.3}\\
Position & 18 & 1.22 & \textbf{1.78} & 1.67 && 0.0 & 0.0 & 0.0\\
Text & 22 & 1.59 & 1.55 & \textbf{1.73} && 59.1 & \textbf{63.6} & 59.1\\
Add & 35 & 0.89 & 1.14 & \textbf{1.17} && 14.3 & 17.1 & \textbf{22.9}\\
Remove & 27 & 1.19 & 1.44 & \textbf{1.59} && 33.3 & 29.6 & \textbf{40.7}\\
Replace & 15 & 1.00 & \textbf{1.20} & \textbf{1.20} && \textbf{33.3} & 20.0 & 13.3\\
\bottomrule
\end{tabular*}
\end{minipage}
\end{table}

To test perceptual preference directly against the source image, we also conduct a 540-pair blind pairwise human evaluation comparing \method with the base editor, VAE-LFA, KV-Edit, and KV-Edit$^+$, preceded by eight isolated warm-up pairs. Every pair displays the source photograph, the editing instructions, and the two candidate outputs side by side on a neutral dark-gray canvas with hashed file names, randomized 50:50 left-right assignment, and globally shuffled order. The interface supports in-place pixel-aligned blinking between the two candidates and simultaneous peeking back to the source photograph. For the base editor and VAE-LFA, 105 final-turn pairs each cover all 15 ten-turn chains of Long-15, all 60 three-turn sessions of EdiVal-60, and 30 sessions stratified across the eight edit types from the remaining 320 sessions of EdiVal-380. For KV-Edit$^+$, 235 pairs span 235 distinct sessions: 195 final-turn pairs covering Long-15, EdiVal-60, and 120 stratified sessions from the remaining EdiVal-380 pool at 15 per edit type, plus 40 turn-1 single-turn removal and replacement pairs, 25 removals and 15 replacements, drawn from the remaining unpicked EdiVal-380 sessions so both methods take the exact same source image as input. For KV-Edit, 95 pairs cover the 75 final-turn sessions of Long-15 and EdiVal-60 together with a 20-pair stratified subset of the turn-1 pool, 12 removals and 8 replacements.

\Cref{tab:human} reports the results from one of the authors as a blind rater, who completed all 540 formal pairs in 2.43 hours of active viewing with a median of 11.1\,s per pair and used in-place source peeking on 98.9\% of pairs. Statistical significance is assessed by two-sided exact binomial sign tests on non-tied pairs and two-sided Wilcoxon signed-rank tests paired by session on outcomes in $\{-1,0,+1\}$, both with Holm correction across the four matchups, alongside 10,000-resample session-level bootstrap 95\% intervals. On the 303 pairs where both candidates also have Gemini Hydrogen turn scores, summing the three judge criteria per session yields VLM ties on 31.0\% of pairs and directional agreement with non-tied human choices on 58.7\% of pairs, 66.7\% against the base editor, 67.9\% against VAE-LFA, 45.5\% against KV-Edit, and 34.8\% against KV-Edit$^+$. Side-by-side comparison against the source thus captures cumulative color and texture drift that single-image turn scoring often compresses into ties.

\begin{table}[!htbp]
\centering
\caption{Blind human pairwise preference for \method against four baselines across 540 randomized pairs. Win, Tie, and Loss are percentages of all pairs; Decisive is the win share among non-tied pairs with 95\% session-level bootstrap intervals across the four main matchups; Sign $p$ and Wilcoxon $p$ are two-sided, with Holm correction across the four main matchups and raw exact sign $p$ on subsets.}
\label{tab:human}
\small
\setlength{\tabcolsep}{4.0pt}
\begin{tabular}{@{}l r rrr r rr@{}}
\toprule
Comparison & $n$ & Win\,$\uparrow$ & Tie & Loss\,$\downarrow$ & Decisive [95\% CI] & Sign $p$ & Wilcoxon $p$\\
\midrule
vs.\ Base editor & 105 & \textbf{93.3} & 1.9 & 4.8 & 95.1 [90.5, 99.0] & $7.3\times 10^{-23}$ & $2.0\times 10^{-19}$\\
\quad Long-15 (turn 10) & 15 & \textbf{100.0} & 0.0 & 0.0 & 100.0\phantom{ [00.0, 00.0]} & $6.1\times 10^{-5\phantom{0}}$ & --\\
vs.\ VAE-LFA & 105 & \textbf{91.4} & 2.9 & 5.7 & 94.1 [89.2, 98.1] & $1.7\times 10^{-21}$ & $1.5\times 10^{-18}$\\
\quad Long-15 (turn 10) & 15 & \textbf{93.3} & 0.0 & 6.7 & 93.3\phantom{ [00.0, 00.0]} & $1.0\times 10^{-3\phantom{0}}$ & --\\
vs.\ KV-Edit & 95 & \textbf{52.6} & 30.5 & 16.8 & 75.8 [65.1, 85.7] & $6.7\times 10^{-5\phantom{0}}$ & $5.7\times 10^{-5\phantom{0}}$\\
\quad Multi-turn final & 75 & \textbf{53.3} & 26.7 & 20.0 & 72.7\phantom{ [00.0, 00.0]} & $1.0\times 10^{-3\phantom{0}}$ & --\\
\quad Turn-1 remove / replace & 20 & \textbf{50.0} & 45.0 & 5.0 & 90.9\phantom{ [00.0, 00.0]} & $0.0117\phantom{000}$ & --\\
vs.\ KV-Edit$^+$ & 235 & 22.1 & \textbf{54.0} & 23.8 & 48.1 [38.5, 57.5] & $0.7730\phantom{000}$ & $0.7003\phantom{000}$\\
\quad Multi-turn final & 195 & 22.6 & \textbf{49.7} & 27.7 & 44.9\phantom{ [00.0, 00.0]} & $0.3634\phantom{000}$ & --\\
\quad Turn-1 remove / replace & 40 & 20.0 & \textbf{75.0} & 5.0 & 80.0\phantom{ [00.0, 00.0]} & $0.1094\phantom{000}$ & --\\
\bottomrule
\end{tabular}
\end{table}

\FloatBarrier
\section{Compute}
\label{app:compute}
Of the 4.18\,s per turn reported in \cref{sec:limits}, measured with exclusive use of an A100 PCIe, attention localization takes 1.40\,s, four-step denoising with both branches 2.69\,s, and decoding with Split-GN and the residual 0.09\,s.

On the 60 sessions of EdiVal-60, measured on a faster GPU node where the four-step base editor takes 0.63\,s per turn and \method takes 2.87\,s, the base editor reaches 5.04 \dE with four steps, 6.47 with 8 or 16 steps, and 6.73 with 28 steps at 3.98\,s per turn. Taking the best of two, four, or eight samples gives 5.23, 5.19, and 5.16 \dE, with four samples taking 2.72\,s per turn, whereas \method reaches 1.54 \dE.

Precomputing the keep pass cannot save the per-step cost either. Across the four denoising steps of Long-15, the median root-mean-square norm of the background habit stays between 0.32 and 0.40, so later steps cannot be skipped. Replacing same-state subtraction on Long-15 with step-wise habit displacements precomputed along a separate keep trajectory from the same initial noise fails to reduce turn-10 far-background drift or boundary seam in \cref{tab:ablation}, and even when combined with dual text routing, Split-GN, and the encoder residual it still leaves 13.87 \dE against 1.47 \dE for same-state \method.

\section{Transfer to OmniGen2}
\label{app:transfer}

\begin{figure}[!t]
\centering
\includegraphics[width=0.80\textwidth]{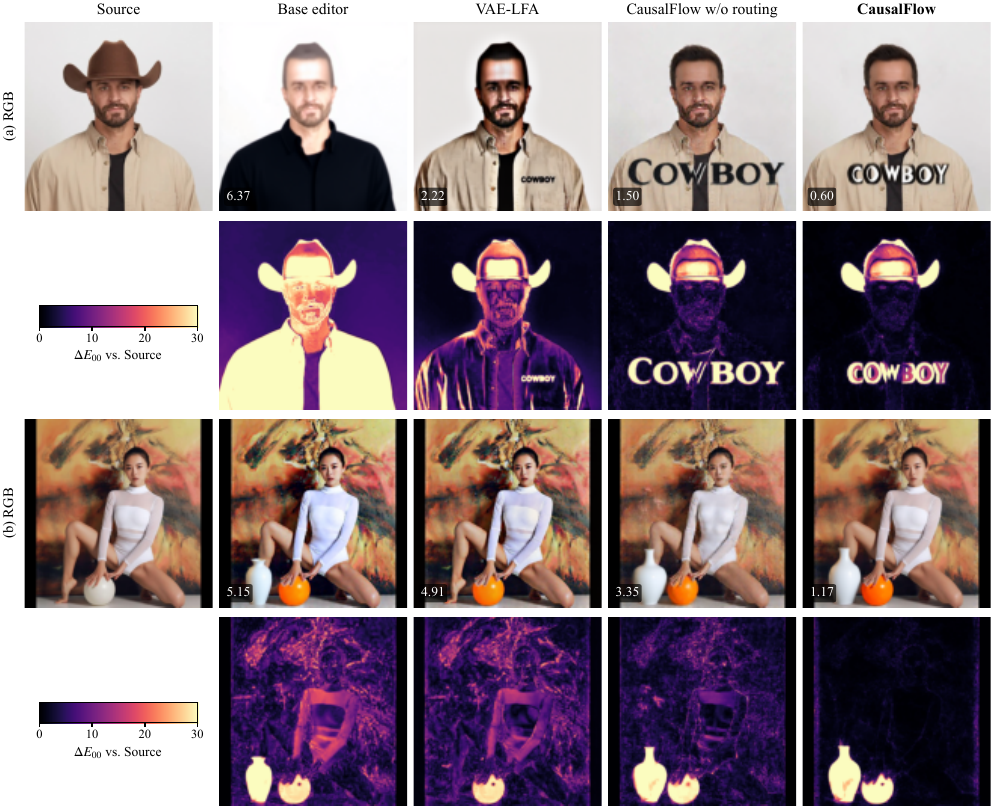}
\caption{Qualitative transfer comparison on OmniGen2 at turn 3 for two three-turn EdiVal sessions, with far-background \dE insets and pixelwise \dE maps against the source.}
\label{fig:app-omnigen2}
\end{figure}

\Cref{fig:app-omnigen2} illustrates two representative sessions from the OmniGen2 evaluation in \cref{sec:exp-transfer,tab:transfer}. In far-background \dE, \method differs from the base editor with $p=0.0003$ and from \method without routing with $p=0.0005$. Under the paired session-level Wilcoxon test across the 20 sessions, execution of full \method does not differ significantly from the base editor or VAE-LFA, with $p=0.28$ and $p=0.81$, and none of the other three judge metrics differs significantly from either baseline, with $p\ge 0.26$. Removing text routing significantly degrades preservation, visual quality, and acceptance, with $p=0.0031$, $p=0.0020$, and $p=0.0013$, while raising raw execution through unmasked over-editing, with $p=0.0040$.

OmniGen2 runs 20 Euler steps with dual classifier-free guidance over 32 single-stream joint attention layers that also modulate by timestep alone without pooled text conditioning. No noun parser, spectral superpixels, bilateral filter, or shadow heads are used: the soft mask is the smoothed norm of the difference between conditional edit and keep velocity predictions over the first five straight-line states, pooled to the token grid. The offset and the scale are 0.16 and 0.22 for this mask, and 0.40 and 0.35 for the envelope; all four were fixed before \method was first run on OmniGen2 and were not changed afterward. Because prompt length varies and shifts the rotary phase of image tokens, routed queries align their first rotary axis to the keep prompt length when scoring keep text keys while scoring edit image keys unshifted under one joint softmax. Over the 20-step grid, the ideal velocity is taken as the constant straight-line velocity from the initial noise to the reference latent, so background updates integrate the routed edit-minus-keep difference smoothly across all steps without dividing by small remaining times near the end of sampling.

\section{Implementation details}
\label{app:impl}

FLUX.2 [klein] 4B is run with four Euler steps on a shifted schedule ending at $t=0$, keep prompt \emph{Keep the image unchanged}, and text sequence length 512. The keep branch runs on the same state as the edit branch at every step and also provides the keep-prompt keys and values for routing. In architectures that, unlike klein, also inject a pooled text vector through adaptive layer normalization, blending that modulation vector at non-target positions with the keep-branch modulation by the weight $1-w_i$ would block this path in the same way. The residual $x_{\mathrm{res}}$ is computed once at the first turn. The random seed is 20261124 for generation and 20261207 for sampling EdiVal sessions. Code will be released.

The envelope of \cref{eq:splitgn} at turn $r$ is
\begin{equation}
\begin{aligned}M^{(r)}=\max\Big(&M^{(r-1)},\;m^{(r)},\\&\mathrm{clip}\Big(\tfrac{\|z^{(r)}-z^{(0)}\|/\sqrt{C}-\tau}{s},0,1\Big)\Big),\end{aligned}
\end{equation}
where $C$ is the number of latent channels, the norm is taken per position, and the offset and scale are fixed at $\tau=0.12$ and $s=0.15$. The envelope only grows over turns. Outside it the correction is the same at every turn, since the cached statistics are constants of the source.

All thresholds below, together with $\tau$ and $s$, were set on four tuning photographs and were not changed afterward. The one at the top of \cref{fig:teaser} belongs to no benchmark, two supply one edit each of Scored-17, and one is the source of chain 13 in Long-15. Without chain 13, far-background drift on Long-15 is 1.42 \dE for \method and 18.62 \dE for the base editor. The sweeps in \cref{app:robust} are sensitivity checks made after the defaults were fixed.

The mask starts from the target nouns of the instruction, which are extracted by prompting the text encoder of klein itself with a fixed few-shot prompt whose examples share no object or scene with any benchmark. If it returns no noun, a deterministic rule takes the first content word of the instruction.

For each noun, the attention that target tokens pay to its text tokens is normalized by its median and its 99.5th percentile, and connected regions above 0.42 form seeds. The source latent is divided into 48 spectral superpixels by Ward clustering on 16 eigenvectors of the normalized Laplacian built from symmetrized self-attention across layers 6 to 14, combined with hidden features from layers 10 to 16 and pooled latents. A superpixel is selected when it overlaps a seed and the edit and keep predictions differ there at the first two noise levels; adjacent superpixels that also differ and attend to the selection are added in at most five rounds. The token mask is upsampled to the latent grid by a latent-guided bilateral filter with radius 2, spatial scale 1.25, and feature scale 0.55. For removal, regions touching the object that activate 15 shadow-sensitive heads are added; these heads were selected on ray-traced synthetic scenes. The shadow regions enter the routing weight, the envelope, and the reshape map $\rho_k$ described next, so the editor can redraw the surface where a shadow has to disappear.

Both the reshape map and the gate of the residual compare fine structure. At every step the high-pass part of the latent, taken with a $5\times5$ binomial kernel, is compared between the previous output and the predicted clean latent. The local cosine over $3\times3$ windows, multiplied by the ratio of the smaller to the larger norm, measures whether the fine structure is kept; one minus this value inside the mask is the reshape map $\rho_k$ of \cref{eq:debias}, and its running maximum over turns, $R^{(r)}$, scales the residual $x_{\mathrm{res}}$ by $1-R^{(r)}$. Over added or removed objects, $\rho_k$ is at least the mask itself.

Instructions about lighting follow a separate rule. It applies when the few-shot call that extracts the target nouns flags a change in the lighting of the scene and finds no target object, when the instruction adds or modifies a light source such as a lamp, and when it contains an illumination word such as \emph{sunlight}; removals are exempt from the last two cases. On such a turn text routing is switched off, habit subtraction acts everywhere outside reshaped fine structure, and the envelope is set to one. Because the envelope never shrinks, the decoder uses current statistics from that turn to the end of the session, which also holds for KV-Edit with our VAE components. On Long-15 the rule applies to seven turns in three chains: turns 1, 6, and 9 of chain 6, turns 3, 7, and 9 of chain 13, and turn 4 of chain 14.

\FloatBarrier
\section{Additional qualitative and ablation visualizations}
\label{app:visuals}

\begin{figure}[!ht]
\centering
\includegraphics[width=\textwidth]{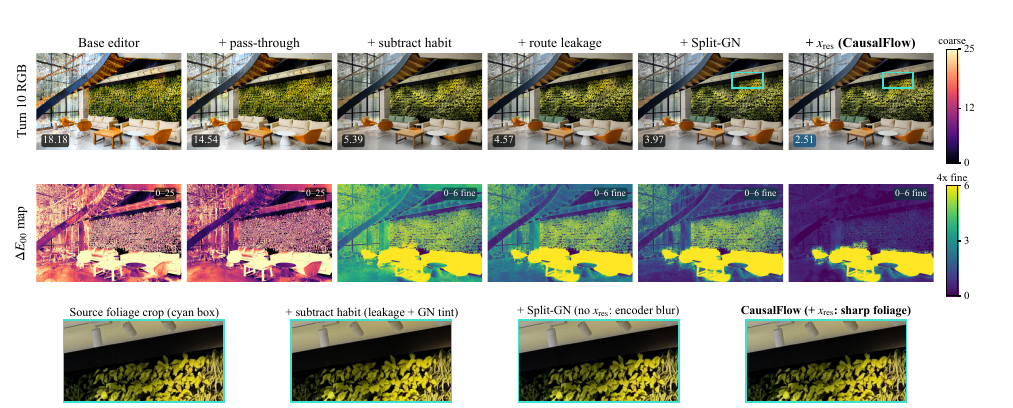}
\caption{Progressive ablation on Long-15 chain 3 at turn 10, following \cref{tab:ablation}. Badges give far-background \dE; columns three to six use a finer 0 to 6 \dE scale and cyan boxes mark the zoomed foliage crops below.}
\label{fig:app-ablation}
\end{figure}

\begin{figure}[!t]
\centering
\includegraphics[width=0.88\textwidth]{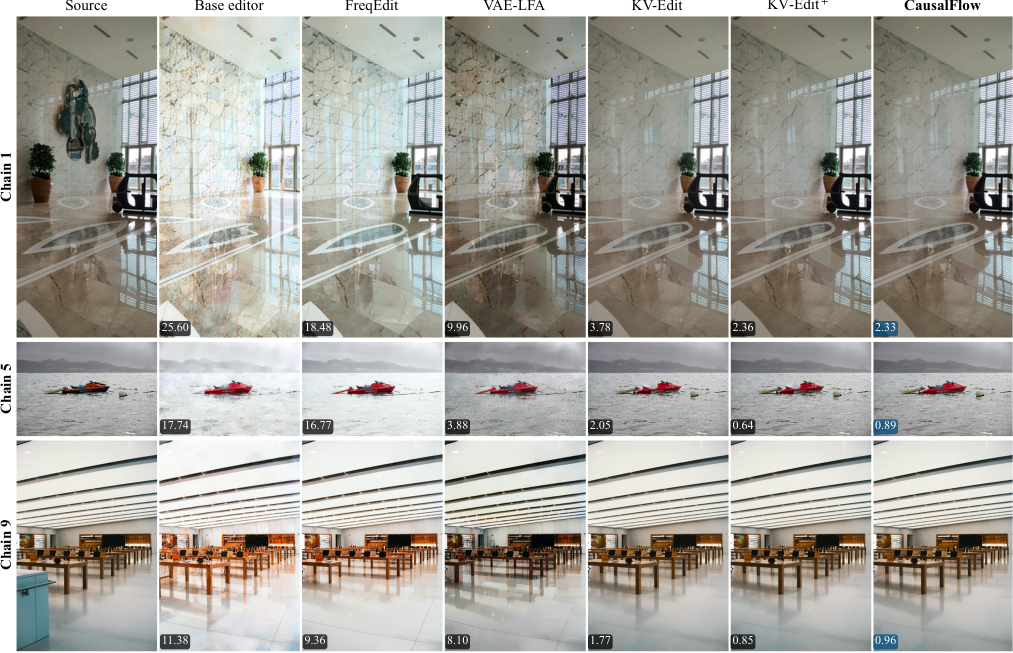}
\caption{Further turn-10 comparisons on Long-15 chains 1, 5, and 9; badges give far-background \dE and KV-Edit$^+$ adds the VAE components of \method to KV-Edit.}
\label{fig:app-qual}
\end{figure}

\Cref{fig:app-ablation} visualizes the progressive ablation of \cref{tab:ablation} on chain 3 at turn 10, using a fourfold finer \dE scale once the habit is removed and a zoomed crop of the living plant wall to isolate GroupNorm tint removal and high-frequency texture restoration by $x_{\mathrm{res}}$. \Cref{fig:app-qual} shows turn-10 comparisons on three further Long-15 chains, 1, 5, and 9.

\FloatBarrier
\section*{Statements}
\paragraph{Data availability.} EdiVal-Agent is publicly available. Code, all photographs outside EdiVal-Agent, and all per-session metrics will be released upon publication.
\paragraph{Ethics.} The blind preference study was carried out by one of the authors, who was not shown which method produced each image. No other human subjects were involved. All photographs outside EdiVal-Agent were downloaded from Unsplash under the Unsplash License.

\end{document}